\documentclass[10pt,twocolumn,letterpaper]{article}

\usepackage{cvpr}              
\definecolor{cvprblue}{rgb}{0.21,0.49,0.74}
\usepackage[pagebackref,breaklinks,colorlinks,allcolors=cvprblue]{hyperref}

\usepackage{multirow}
\usepackage{dsfont}
\usepackage{makecell}

\usepackage{xcolor}
\usepackage{framed}

\usepackage[most]{tcolorbox}

\newtcolorbox{prompt}{
    colback=gray!10,
    colframe=gray!10, 
    boxrule=0pt,
    arc=2pt,
    left=6pt,
    right=6pt,
    top=5pt, 
    bottom=5pt, 
    before skip=5pt,
    after skip=6pt,
    breakable,
    fontupper=\small, 
}

\def\confName{CVPR}
\def\confYear{2027}

\title{Agentic-DocVQA: From Tool Use to Reliable and Evidence-Grounded DocVQA}

\author{
\textbf{Hiuyi Cheng\textsuperscript{1}\thanks{Equal contribution.}},
\textbf{Xudong Xie\textsuperscript{2}\footnotemark[1]},
\textbf{Yihua Teng\textsuperscript{2}},
\textbf{Nuo Xu\textsuperscript{2}},
\\
\textbf{Jihao Wu\textsuperscript{2}},
\textbf{Dandan Tu\textsuperscript{2}},
\textbf{Lianwen Jin\textsuperscript{1}\thanks{Corresponding authors.}},
\textbf{Minghui Liao\textsuperscript{2}\footnotemark[2]} 
\\
\textsuperscript{1}South China University of Technology,
\textsuperscript{2}Huawei Technologies Co., Ltd.
\\
\texttt{cheng.hiuyi329@gmail.com, xiexudong6@huawei.com, eelwjin@scut.edu.cn}
\\
}

\begin{document}
\vspace{-6mm}
\maketitle
\vspace{-6mm}
\begin{abstract}
Document Visual Question Answering (DocVQA) requires multimodal large language models (MLLMs) to locate and reason over information distributed across document pages and heterogeneous visual elements, including text, tables, charts, and figures. Despite recent advances, complex DocVQA requires more than direct image interpretation: agents must identify relevant pages and regions, select tools to extract and process evidence, preserve the provenance of intermediate observations, and control execution before answering. We introduce \textbf{Agentic-DocVQA}, a training-free, single-agent framework that organizes tool-augmented document understanding through four complementary mechanisms: \textbf{Explore}, which enables hierarchical document exploration and model-driven page selection; \textbf{Orchestrate}, which coordinates heterogeneous tools according to question requirements; \textbf{Ground}, which maintains a source-linked evidence ledger and supports evidence-answer consistency checking; and \textbf{Control}, which regulates execution through tool-call validation, duplicate suppression, budget management, and answer finalization. Together, these mechanisms establish a structured execution process without requiring additional specialized agents or model training. Experiments across three MLLMs and five DocVQA benchmarks show that Agentic-DocVQA consistently outperforms direct-answer baselines, achieving an average improvement of 5.0\% across all 15 model-benchmark combinations. These results demonstrate the effectiveness of systematically organizing agent execution for DocVQA.
\end{abstract}

\vspace{-6mm}
\section{Introduction}

\begin{figure*}[!htbp]
    \includegraphics[width=\linewidth]{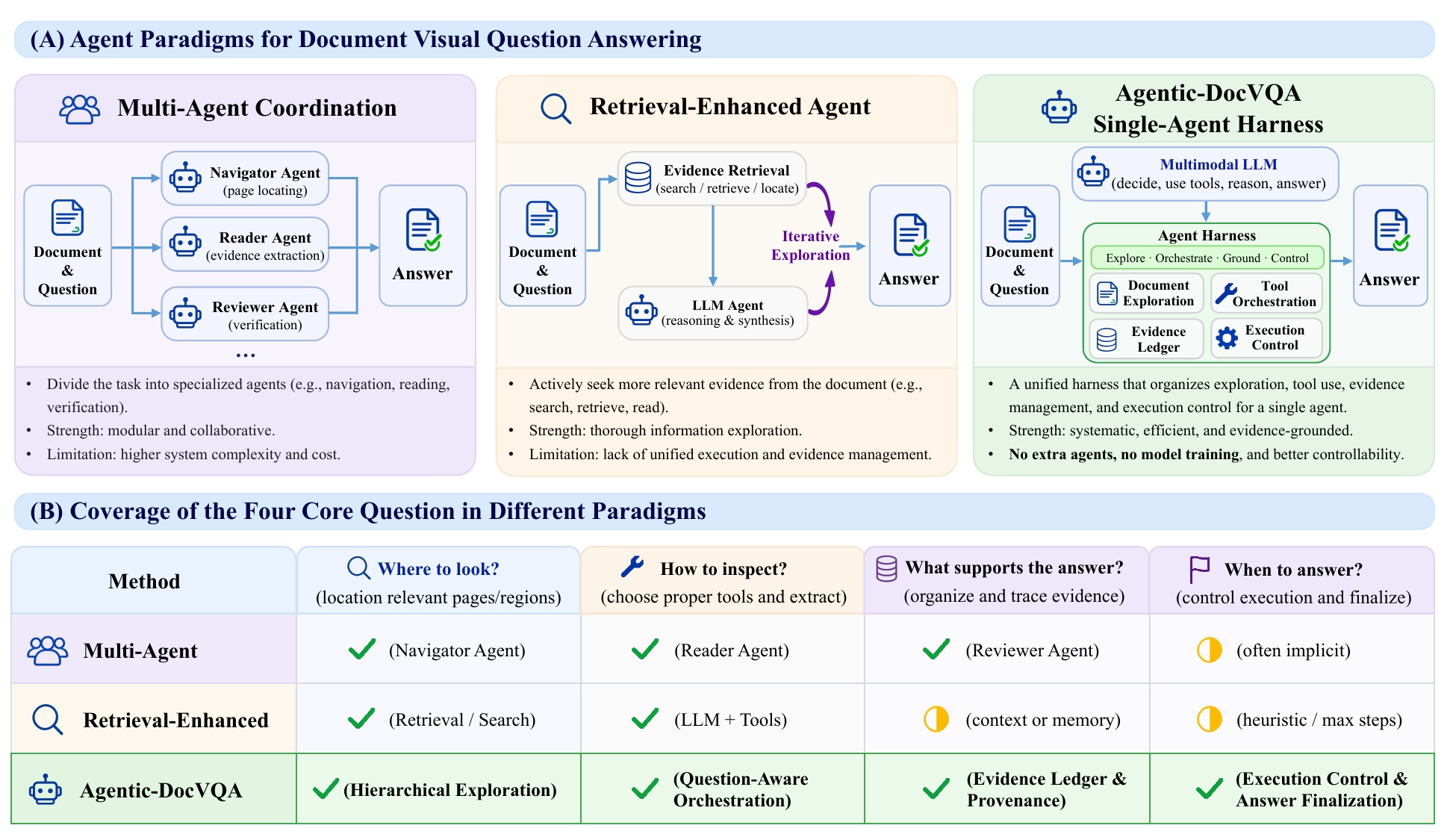}
    \centering
    \caption{\textbf{Comparison of existing document-agent paradigms and Agentic-DocVQA:} (a) multi-agent coordination with specialized agents; (b) retrieval- and information-seeking agents driven by iterative evidence discovery; and (c) Agentic-DocVQA, a training-free single-agent architecture integrating four complementary mechanisms---Explore, Orchestrate, Ground, and Control---for document exploration, tool coordination, evidence management, and execution control.}
    \label{fig: compare}
    \vspace{-6mm}
\end{figure*}

Document Visual Question Answering (DocVQA)\citep{mathew2021docvqa} requires multimodal large language models (MLLMs) to locate and reason over information distributed across multiple pages and heterogeneous visual elements, including text, tables, charts, and figures. Answering complex questions often involves more than direct visual interpretation: an agent must identify relevant pages and regions, select appropriate tools to extract and process evidence, integrate intermediate observations, and determine when sufficient evidence has been collected. Although tool augmentation provides access to OCR, layout analysis, structured extraction, and computation, tool availability alone does not ensure effective utilization. The central challenge is therefore to systematically organize document exploration, tool invocation, evidence management, and execution control.

Existing document agents can be broadly characterized by two representative paradigms, as illustrated in Figure~\ref{fig: compare}. \textbf{Multi-agent coordination}~\citep{sun-etal-2025-docagent,zhu-etal-2026-doclens,lin-etal-2026-mm,lin2026knowforge} decomposes document understanding into specialized roles, such as document navigation, evidence retrieval, reading, and answer verification. While facilitating specialized processing, this approach introduces additional inter-agent coordination and information-transfer overhead. \textbf{Retrieval- and information-seeking agents}~\citep{jain-etal-2025-simpledoc,zhang-etal-2026-towards-agentic} instead employ iterative information discovery to progressively retrieve and inspect relevant content. Although these approaches improve evidence acquisition, they primarily emphasize role specialization or information seeking, rather than systematically organizing the complete execution lifecycle, including heterogeneous tool coordination, provenance-aware evidence management, and execution control.

We argue that reliable document understanding requires addressing four fundamental questions: \textbf{Where to look? How to inspect? What supports the answer? and When to answer?} To this end, we propose \textbf{Agentic-DocVQA}, a training-free, single-agent framework that organizes tool-augmented document understanding through four complementary designs. \textbf{Explore} enables hierarchical document exploration and model-driven page selection; \textbf{Orchestrate} coordinates heterogeneous tools according to question requirements; \textbf{Ground} maintains a source-linked evidence ledger and performs lightweight evidence-answer consistency checking; and \textbf{Control} regulates execution through tool-call validation, duplicate suppression, budget management, and answer finalization. Together, these designs establish a structured execution process without requiring additional specialized agents or model fine-tuning.

We evaluate Agentic-DocVQA using three multimodal models across five document understanding benchmarks, comparing it with direct multimodal inference and a general tool-calling baseline. Experimental results demonstrate consistent improvements over direct-answer baselines across all evaluated model-benchmark combinations. Further analyses examine the contributions of the four designs, demonstrating the effectiveness of systematically organizing agent execution for reliable multimodal document question answering.

Our contributions are summarized as follows:
\begin{itemize}
    \item We propose \textbf{Agentic-DocVQA}, a training-free, single-agent harness for DocVQA.
    \item We introduce four complementary mechanisms, namely \textbf{Explore}, \textbf{Orchestrate}, \textbf{Ground}, and \textbf{Control}, enabling adaptive document exploration, parallel tool orchestration, provenance-aware evidence management, and reliable execution.

    \item We evaluate Agentic-DocVQA across three MLLMs and five DocVQA benchmarks, achieving an average gain of 5.0\% over direct-answer baselines, with further ablations validating the proposed designs.
\end{itemize}

\section{Related Work}

\subsection{Multimodal Document Question Answering}

Methods for DocVQA have evolved from OCR-based pipelines toward vision-language model (VLM)-based approaches that jointly interpret textual and visual information. While traditional systems rely on text extraction and task-specific processing, they may lose spatial and structural information. Recent studies have explored integrating visual and textual representations for document understanding. DocVLM~\citep{nacson2025docvlm} incorporates OCR-based representations into VLMs for fine-grained document reading, while VisRAG~\citep{yu2025visrag} and VDocRAG~\citep{tanaka2025vdocrag} leverage visual page representations to preserve layout information during retrieval. M3DocVQA~\citep{cho2025m3docvqa} introduces M3DocRAG for cross-page and cross-document evidence retrieval, while NeuSym-RAG~\citep{cao2025neusym} combines neural and symbolic retrieval through multi-view document structuring. However, complex DocVQA requires more than content retrieval, involving iterative exploration and adaptive inspection of heterogeneous document elements.

\vspace{-1mm}
\subsection{Agentic Document Question Answering}
\vspace{-1mm}

Recent studies have explored agent-based approaches for interactive document exploration and multi-step reasoning. MDocAgent~\citep{han2025mdocagent} employs specialized agents to integrate textual and visual information, while DocAgent~\citep{sun-etal-2025-docagent} constructs hierarchical document outlines and interactive reading interfaces with reviewer-based answer verification. DocLens~\citep{zhu-etal-2026-doclens} introduces tool-augmented multi-agent collaboration for hierarchical evidence localization and answer adjudication, while KnowForge~\citep{lin2026knowforge} adopts role-specialized agents for document retrieval, evidence reading, and answer synthesis. ORCA~\citep{lassoued2026orca} further explores collaborative reasoning among modality-specific agents, incorporating adaptive routing and debate-based answer verification.

Beyond specialized agent collaboration, studies formulate document question answering as an information-seeking process. SimpleDoc~\citep{jain-etal-2025-simpledoc} employs a VLM-based reasoner with a dual-cue page retriever, whereas DocDancer~\citep{zhang-etal-2026-towards-agentic} and MM-Doc-R1~\citep{lin-etal-2026-mm} explore tool-driven document exploration and multi-turn agent learning, respectively. Doc-V*~\citep{zheng2026docvstar} explores active page navigation and evidence aggregation, while DocPilot~\citep{liang2026docpilot}, MARDoc~\citep{chen2026mardoc}, and DocSkill~\citep{huang2026docskill} investigate agent orchestration, structured memory, and adaptive skill learning, respectively. However, tool-use effectiveness varies across models and settings~\citep{ak2026empirical}, and reliable coordination of heterogeneous tools with traceable evidence remains challenging.

\subsection{Tool Use and Agent Execution Frameworks}

Tool use has been widely studied as a general capability for extending LLM reasoning through external tools and environments. ReAct~\citep{yao2023react} interleaves reasoning and actions based on environmental observations, while Toolformer~\citep{schick2023toolformer} explores learning when and how to invoke external APIs. ART~\citep{paranjape2023art} further integrates multi-step reasoning with programmatic tool execution. System-level approaches, such as HuggingGPT~\citep{shen2023hugginggpt} and Chameleon~\citep{lu2023chameleon}, employ LLMs as task planners to coordinate heterogeneous models and tools. API-Bank~\citep{li2023apibank}, ToolLLM~\citep{qin2024toolllm}, and Gorilla~\citep{patil2024gorilla} further investigate API selection, invocation, and tool-use capabilities. For multimodal tasks, MM-REACT~\citep{yang2023mmreact} and OpenVLHarness~\citep{zhou2026openvlharness} extend tool-augmented interaction to visual models and heterogeneous multimodal tools.

General-purpose QA methods commonly extend LLM reasoning through external knowledge retrieval. For example, WebGPT~\citep{nakano2021webgpt} employs browser-based interaction to retrieve web evidence for long-form question answering, while IRCoT~\citep{trivedi2023ircot} interleaves textual retrieval with reasoning for multi-hop QA. FLARE~\citep{jiang2023flare} performs active retrieval based on predicted future content and generation confidence, while Self-RAG~\citep{asai2024selfrag} adaptively retrieves and evaluates external evidence through self-reflection. 

In contrast, DocVQA requires models to jointly interpret textual content and spatial layout in visually structured documents~\citep{wang2024docllm}, perform global reasoning across pages~\citep{blau2024gram}, and retrieve and integrate evidence from heterogeneous visual modalities~\citep{cho2024m3docrag,jain-etal-2025-simpledoc}. Thus, it requires document-aware evidence acquisition and structural reasoning beyond general-purpose tool use.

\begin{figure*}[htbp]
    \centering
    \includegraphics[width=\linewidth]{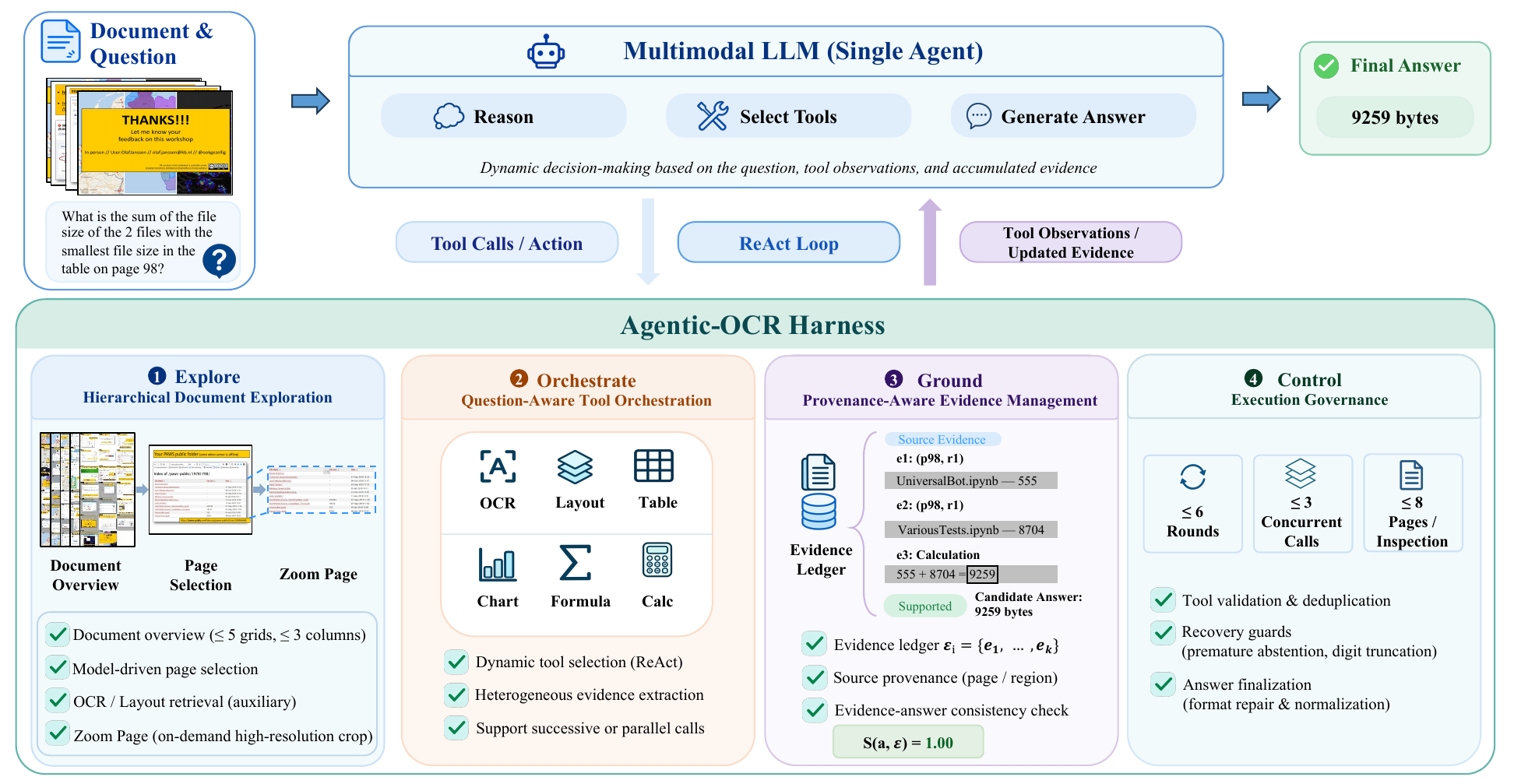}
    \caption{Overview of Agentic-OCR, a single-agent framework for document visual question answering. A single multimodal LLM interacts with the framework through a ReAct-style loop, dynamically selecting tools based on the question and accumulated observations. Agentic-OCR organizes the execution process into four complementary components: (1) \textbf{Explore}, which supports hierarchical document exploration, model-driven page selection, and on-demand visual inspection; (2) \textbf{Orchestrate}, which enables question-aware coordination of heterogeneous tools; (3) \textbf{Ground}, which maintains source-linked evidence and performs evidence-answer consistency checking; and (4) \textbf{Control}, which enforces execution constraints, handles potential failures, and ensures reliable answer finalization.}
    \label{fig: main}
    \vspace{-6mm}
\end{figure*}

\vspace{-2mm}
\section{Agentic-DocVQA}

\subsection{Overview}

Given a multi-page document $D=\{I_1,I_2,\ldots,I_N\}$ and a question $Q$, Agentic-DocVQA employs a single multimodal large language model (MLLM) to perform document exploration, evidence acquisition, and answer generation. As illustrated in Figure~\ref{fig: main}, the framework consists of four complementary components: \textbf{Explore}, \textbf{Orchestrate}, \textbf{Ground}, and \textbf{Control}. Explore enables hierarchical document navigation and fine-grained visual inspection; Orchestrate coordinates heterogeneous tools according to question requirements; Ground maintains source-linked evidence; and Control regulates execution and answer finalization.

Agentic-DocVQA follows a \textbf{ReAct-style iterative interaction paradigm}~\citep{yao2023react}, where the MLLM dynamically determines its next action based on the question, document overview, accumulated evidence, and interaction history. At each step $t$, the action is generated according to
\begin{equation}
a_t \sim \pi_{\theta}\left(
\cdot \mid Q,O,\mathcal{E}_t,\mathcal{H}_t,
\mathcal{T},\mathcal{I}_t
\right),
\label{eq:agent_policy}
\end{equation}

where $O$ denotes the document overview, $\mathcal{E}_t$ represents accumulated evidence, $\mathcal{H}_t$ denotes interaction history, $\mathcal{T}$ is the available tool set, and $\mathcal{I}_t$ represents the execution instructions. The action can invoke tools or generate a final answer. The harness validates and executes tool calls, records their observations, and returns the results to the MLLM, forming an adaptive execution loop without a predefined tool sequence.

\subsection{Explore: Hierarchical Document Exploration}

\textbf{Document Overview and Page Selection.}
Agentic-DocVQA constructs a global visual overview by organizing document pages into a limited number of ordered grids. Given $N$ pages, the grouping interval is determined by
\begin{equation}
\Delta=\max\left(
\left\lceil\frac{N}{G_{\max}}\right\rceil,1
\right),
\end{equation}

where $G_{\max}=5$ is the maximum number of overview grids. Consecutive pages are arranged in their original order, with up to three columns per grid. Each page retains its original index to preserve correspondence with subsequent page-level operations.

Based on the overview, the MLLM identifies potentially relevant pages using textual clues, document structures, and visual layouts. When additional localization is required, an auxiliary OCR- and layout-based retrieval mechanism provides candidate pages. Let $\mathcal{Q}$ denote the effective query token set and $\mathcal{T}_n$ the OCR token set of page $n$. Their lexical overlap is calculated as
\begin{equation}
L_n=\frac{|\mathcal{Q}\cap\mathcal{T}_n|}
{\max(1,|\mathcal{Q}|)}.
\end{equation}

An indicator $H_n\in\{0,1\}$ denotes whether the page contains the requested evidence type. Page relevance score is
\begin{equation}
S_n=\min(1,0.75L_n+0.25H_n).
\end{equation}

The top-ranked candidates (up to five pages) are returned with their relevance scores and matching information. These scores serve as auxiliary localization signals, while the MLLM makes the final page-selection decision.

\textbf{Zoom Page for Fine-Grained Inspection.}
Since overview grids provide limited visual resolution, Agentic-DocVQA incorporates a \textbf{Zoom Page} tool for on-demand inspection. The MLLM determines the target page $p_t$ and spatial bounding box $b_t$, and the harness extracts the corresponding region from the original page:
\begin{equation}
Z_t=\operatorname{Crop}(I_{p_t},b_t).
\end{equation}

The resulting crop is returned as a visual observation, allowing the MLLM to inspect fine-grained details such as small text, chart labels, numerical values, and table cells. Previously generated visual observations can also be used for progressive inspection of smaller regions.

\subsection{Orchestrate: Question-Aware Tool Orchestration}

\textbf{Unified Tool Interface.}
Agentic-DocVQA provides a unified interface covering page retrieval, page inspection, structured extraction, visual zooming, numerical computation, and evidence verification. The main tool capabilities are summarized in Table~\ref{tab:agentic_tools}.

\begin{table}[t]
\centering
\caption{Tool capabilities provided by Agentic-DocVQA.}
\label{tab:agentic_tools}
\footnotesize
\setlength{\tabcolsep}{3pt}
\renewcommand{\arraystretch}{1.05}
\scalebox{0.9}{
\begin{tabular}{p{0.35\linewidth}p{0.55\linewidth}}
\hline
\textbf{Capability} & \textbf{Function} \\
\hline
Page Retrieval & Locates candidate pages using OCR and layout cues. \\
Page Inspection & Provides detailed textual and layout observations. \\
Structured Extraction & Extracts text, tables, charts, and mathematical expressions. \\
Visual Zooming & Crops selected visual regions for detailed inspection. \\
Numerical Computation & Performs calculations over extracted evidence. \\
Evidence Verification & Assesses textual and numerical correspondence between answers and evidence. \\
\hline
\end{tabular}
}
\vspace{-6mm}
\end{table}

\textbf{Dynamic Tool Selection.}
The MLLM dynamically selects tools and determines their arguments according to question requirements, expected answer types, and accumulated observations. For example, textual questions may require page inspection and text extraction, whereas numerical questions may involve chart parsing followed by computation. Questions requiring multiple evidence sources can trigger successive or parallel tool calls.

After each invocation, the returned observations are incorporated into the interaction context to guide subsequent decisions. The harness validates and executes the generated calls, allowing independent operations to run concurrently while preserving their original invocation order. This enables adaptive coordination of heterogeneous tools within a single-agent architecture.

\subsection{Ground: Provenance-Aware Evidence Management}

\textbf{Evidence Ledger Construction.}
To preserve the correspondence between intermediate observations and their sources, Agentic-DocVQA maintains an explicit \textbf{Evidence Ledger} throughout execution. Each tool invocation generates a structured record containing its tool identity, invocation arguments, execution status, returned observation, and execution time. Source information, such as page indices and spatial regions, is retained whenever available. The ledger is represented as
\begin{equation}
\mathcal{E}_t=\{e_1,e_2,\ldots,e_K\},
\end{equation}

where each record is defined as
\begin{equation}
e_i=(\tau_i,a_i,s_i,r_i,\delta_i),
\end{equation}

with $\tau_i$, $a_i$, $s_i$, $r_i$, and $\delta_i$ denoting the tool identity, invocation arguments, execution status, returned observation, and execution time, respectively. Both successful and failed operations are retained. Returned observations are also appended to the interaction history, enabling the MLLM to reuse previously acquired information.

\textbf{Evidence Context Management.}
To prevent accumulated observations from exceeding the context budget, Agentic-DocVQA constructs a compact evidence representation when the tool interaction budget is exhausted. Given a total character budget $B$ and $K$ evidence records, the approximate allocation per record is
\begin{equation}
b_{\mathrm{entry}}\approx\frac{B}{K},
\end{equation}

subject to a minimum space allocation for each entry. In our implementation, $B=12{,}000$. Each entry retains its tool identity and a compact representation of its result, while the complete execution trajectory is separately preserved for inspection and auditing.

The original question, document overview, and compact evidence representation are then provided to the MLLM for final answer generation without further tool access.

\textbf{Evidence-Answer Consistency Checking.}
Agentic-DocVQA additionally provides an optional evidence support checker to evaluate the correspondence between a candidate answer $a$ and an evidence record $e$. The support score is defined as
\begin{equation}
C(a,e)=
\begin{cases}
C_{\mathrm{num}}(a,e), & \text{numerical},\\
C_{\mathrm{text}}(a,e), & \text{textual},\\
0.7C_{\mathrm{num}}(a,e)+0.3C_{\mathrm{text}}(a,e),
& \text{mixed},
\end{cases}
\end{equation}

where $C_{\mathrm{num}}$ and $C_{\mathrm{text}}$ denote numerical and textual coverage, respectively. Textual matching excludes common stopwords and uninformative short fragments, while numerical answers are checked against values appearing in the evidence.

The overall support score is determined by the maximum coverage across available evidence sources:
\begin{equation}
C(a,\mathcal{E}_t)=
\max_{e\in\mathcal{E}_t}C(a,e).
\end{equation}

An answer is marked as supported when its score reaches a predefined threshold of $0.5$. This lightweight lexical and numerical consistency check serves as an auxiliary signal rather than a guarantee of semantic correctness or a mandatory stage for every answer.

\subsection{Control: Execution Governance}

\textbf{Execution Constraints.}
Agentic-DocVQA employs a deterministic controller to validate model-generated tool interactions, suppress duplicate operations, and enforce execution budgets. Given a proposed action $a_t$, the controller determines its execution as
\begin{equation}
\tilde{a}_t=\mathcal{C}(a_t,\mathcal{H}_t)=
\begin{cases}
\operatorname{Reuse}(\sigma(a_t)),&
\sigma(a_t)\in\Sigma_t,\\
\operatorname{Execute}(a_t),&
\operatorname{Valid}(a_t)=1,\ t<T_{\max},\\
\operatorname{Finalize},&
t=T_{\max},\\
\operatorname{Reject}(a_t),&
\text{otherwise},
\end{cases}
\end{equation}

where $\sigma(a_t)$ denotes the normalized tool-call signature and $\Sigma_t$ contains previously executed operations. The interaction is bounded to $T_{\max}=6$ rounds, with the final round reserved for answer generation. Independent tool calls support a maximum concurrency of three, while each page inspection is limited to eight pages.

\textbf{Execution Recovery.}
Agentic-DocVQA incorporates lightweight recovery guards for premature abstention and numerical truncation. The recovery trigger is formulated as
\begin{equation}
g_t=
\begin{cases}
\operatorname{Inspect},&
a_t=\operatorname{Abstain}
\land n_t^{\mathrm{ins}}=0,\\
\operatorname{Reinspect},&
Q\in\mathcal{Q}_{\mathrm{num}}
\land
\exists v\in\mathcal{V}(\mathcal{E}_t):
\hat{v}\subset_{\mathrm{str}}v,\\
\operatorname{Continue},&
\text{otherwise},
\end{cases}
\end{equation}

where $n_t^{\mathrm{ins}}$ denotes the number of inspected pages, $\mathcal{Q}_{\mathrm{num}}$ represents numerical questions, $\hat v$ is a predicted numerical value, and $\mathcal{V}(\mathcal{E}_t)$ denotes numerical values in the collected evidence. The relation $\subset_{\mathrm{str}}$ indicates a strict substring relationship.

Specifically, premature abstention triggers page inspection before the answer is finalized, while potential digit truncation triggers re-inspection of the corresponding evidence. These deterministic guards initiate recovery, whereas subsequent evidence reassessment and answer revision remain model-driven.

\textbf{Answer Finalization.}
Upon termination, the controller disables further tool access and enforces a standardized answer format through answer-block parsing and format repair, followed by restricted normalization of eligible abstention expressions and numerical answers. Both original and normalized predictions are retained for evaluation.

\subsection{Instruction-Guided Agent Execution}

Agentic-DocVQA employs five complementary prompt categories to guide the MLLM throughout execution: system instructions, document overview instructions, question-aware instructions, tool descriptions, and controller instructions. They respectively establish general execution principles, provide document-level context, guide task-specific evidence acquisition, describe tool usage, and handle exceptional execution states. Their composition at step $t$ is formulated as

\begin{equation}
\begin{aligned}
\mathcal{I}_t={}&
\mathcal{I}_{\mathrm{sys}}
\oplus\mathcal{I}_{\mathrm{overview}}
\oplus\mathcal{I}_{\mathrm{question}}\\
&\oplus\mathcal{I}_{\mathrm{tool}}
\oplus\mathcal{I}_{\mathrm{controller}}(s_t),
\end{aligned}
\label{eq:instruction_policy}
\end{equation}

where $s_t$ denotes the execution state and $\oplus$ represents instruction composition. The five prompt categories guide MLLM decisions within the ReAct loop without prescribing a fixed execution trajectory. Prompts and triggering conditions are provided in the supplementary material.

\section{Experiments}

\textbf{Benchmarks.} We evaluate Agentic-DocVQA on five document question answering benchmarks, including ChartQA~\citep{masry-etal-2022-chartqa}, TableVQA-Bench~\citep{kim2024tablevqabench}, DUDE~\citep{Van_Landeghem_2023_ICCV}, LongDocURL~\citep{deng-etal-2025-longdocurl}, and MMLongBench-Doc~\citep{ma2024mmlongbenchdoc}. These benchmarks cover diverse document structures and question types, including text, tables, charts, figures, and multi-page reasoning. We follow the official evaluation protocols and report relaxed accuracy for ChartQA, average accuracy for TableVQA-Bench, ANLS for DUDE, generalized accuracy for LongDocURL, and GPT-4o Judge scores for MMLongBench-Doc.

\textbf{Models and Baselines.} We evaluate three representative multimodal large language models: Qwen3.5-9B~\citep{qwen3.5}, Kimi K3~\citep{kimiteam2026k3}, and GPT-6 Astra~\citep{openai2026gpt6astra}. We consider three evaluation settings: (1) \textbf{Baseline}, where the MLLM answers questions without external tool calls; (2) \textbf{Tool-Calling}, where the MLLM accesses available tools through a generic tool-use interface without the proposed structured harness; and (3) \textbf{Ours}, which applies the complete Agentic-DocVQA framework. Unless otherwise specified, the main comparison is conducted under Thinking Mode.

\subsection{Main Results}

As shown in Table~\ref{tab:main_think}, Agentic-DocVQA consistently outperforms direct inference across all three MLLMs and five benchmarks, demonstrating its general effectiveness across diverse document understanding tasks. Notably, the improvements are particularly pronounced on ChartQA and DUDE, where the proposed framework achieves gains of up to 13.80\% and 10.97\%, respectively.

The comparison with Tool-Calling further highlights the importance of structured agent execution. Despite having access to the same underlying tools, Tool-Calling consistently underperforms the direct Baseline across all five benchmarks. In contrast, Agentic-DocVQA effectively coordinates document exploration, tool utilization, and evidence verification, demonstrating that effective tool orchestration is more important than tool availability alone.

\begin{table*}[!t]
\centering
\caption{\textbf{Performance comparison under Thinking Mode across three MLLMs on five DocVQA benchmarks.}}
\label{tab:main_think}
\setlength{\tabcolsep}{5pt}
\renewcommand{\arraystretch}{1.2}
\resizebox{0.7\textwidth}{!}{
\begin{tabular}{ll*{3}{c}*{2}{c}*{2}{c}}
\hline
\multirow{2}{*}{\textbf{Dataset}}
& \multirow{2}{*}{\textbf{Metric}}
& \multicolumn{3}{c}{\textbf{Qwen3.5-9B}}
& \multicolumn{2}{c}{\textbf{Kimi K3}}
& \multicolumn{2}{c}{\textbf{GPT-6 Astra}} \\
\cline{3-5}
\cline{6-7}
\cline{8-9}
& & \textbf{Baseline} & \textbf{Tool-Calling} & \textbf{Ours}
& \textbf{Baseline} & \textbf{Ours}
& \textbf{Baseline} & \textbf{Ours} \\
\hline
ChartQA\_TEST~\citep{masry-etal-2022-chartqa}
& Relaxed-Acc
& 78.32 & 45.32 & \textbf{88.64}
& 81.96 & \textbf{91.64}
& 74.64 & \textbf{88.44} \\

TableVQA-Bench~\citep{kim2024tablevqabench}
& Avg. Acc
& 87.10 & 82.80 & \textbf{89.70}
& 93.90 & \textbf{94.60}
& 91.17 & \textbf{92.63} \\

DUDE~\citep{Van_Landeghem_2023_ICCV}
& ANLS
& 54.29 & 51.88 & \textbf{62.27}
& 57.56 & \textbf{64.61}
& 54.44 & \textbf{65.41} \\

LongDocURL~\citep{deng-etal-2025-longdocurl}
& Gen. Acc
& 56.06 & 51.31 & \textbf{56.61}
& 60.42 & \textbf{61.06}
& 60.42 & \textbf{60.86} \\

MMLongBench~\citep{ma2024mmlongbenchdoc}
& GPT-4o Judge
& 57.03 & 49.40 & \textbf{58.30}
& 63.24 & \textbf{65.17}
& 55.91 & \textbf{61.50} \\
\hline
\multicolumn{2}{c}{\textbf{Average}}
& \multicolumn{3}{r}{\textbf{+4.54}}
& \multicolumn{2}{r}{\textbf{+4.00}}
& \multicolumn{2}{r}{\textbf{+6.45}} \\
\hline
\end{tabular}
}
\vspace{-4mm}
\end{table*}

\subsection{Reasoning Mode Analysis}

We further investigate whether structured agent execution can compensate for the absence of explicit thinking capabilities. Using Qwen3.5-9B, we compare direct inference under Non-thinking and Thinking Modes with Agentic-DocVQA under Non-thinking Mode. The results are reported in Table~\ref{tab:ablation_qwen_unthink}.

\begin{table}[!t]
\centering
\caption{\textbf{Comparison between Non-thinking and Thinking inference using Qwen3.5-9B.}}
\label{tab:ablation_qwen_unthink}
\setlength{\tabcolsep}{4pt}
\renewcommand{\arraystretch}{1.2}
\resizebox{\columnwidth}{!}{
\begin{tabular}{llccc}
\hline
\multirow{2}{*}{\textbf{Dataset}}
& \multirow{2}{*}{\textbf{Metric}}
& \multicolumn{2}{c}{\textbf{Non-thinking Mode}}
& \textbf{Thinking Mode} \\
\cline{3-4}
\cline{5-5}
& & \textbf{Baseline} & \textbf{Ours} & \textbf{Baseline} \\
\hline
ChartQA\_TEST~\citep{masry-etal-2022-chartqa}
& Relaxed-Acc
& 77.96 & \textbf{85.52} & 78.32 \\

TableVQA-Bench~\citep{kim2024tablevqabench}
& Avg. Acc
& 70.47 & \textbf{87.53} & 80.77 \\

DUDE~\citep{Van_Landeghem_2023_ICCV}
& ANLS
& 52.51 & \textbf{61.78} & 54.29 \\

LongDocURL~\citep{deng-etal-2025-longdocurl}
& Gen. Acc
& 40.20 & 52.88 & \textbf{56.06} \\

MMLongBench~\citep{ma2024mmlongbenchdoc}
& GPT-4o Judge
& 38.31 & 52.43 & \textbf{57.03} \\
\hline
\end{tabular}
}
\end{table}

Agentic-DocVQA substantially improves performance under Non-thinking Mode, outperforming direct inference by 7.56\%, 17.06\%, and 9.27\% on ChartQA, TableVQA-Bench, and DUDE, respectively. Notably, Non-thinking Ours even surpasses the Thinking Baseline on these three benchmarks. On the other two long-document benchmarks, LongDocURL and MMLongBench-Doc, it also achieves competitive results, with performance gaps of only 3.18\% and 4.60\%, respectively.

These results demonstrate that structured agent execution can partially compensate for the absence of explicit thinking, achieving comparable or even better performance than the Thinking Baseline across diverse document understanding tasks. This further suggests that effective tool orchestration and explicit evidence management can provide an alternative to relying solely on the model's internal reasoning capabilities.

\subsection{Ablation Studies}

\subsubsection{Component-wise Ablation}

We investigate the contributions of the four core components in Agentic-DocVQA by individually removing Explore, Orchestrate, Ground, and Control while keeping the remaining components unchanged. The results are reported in Table~\ref{tab:ablation}.

\begin{table}[!t]
\centering
\caption{\textbf{Component-wise ablation of Agentic-DocVQA.}}
\label{tab:ablation}
\resizebox{\linewidth}{!}{
\begin{tabular}{lcc}
\hline
\textbf{Method} &
\textbf{ChartQA} &
\textbf{MMLongBench-Doc} \\
\hline
Tool-Calling & 45.32 & 49.40 \\
\hline
w/o Explore      & 61.36 & 53.99 \\
w/o Orchestrate  & 64.16 & 60.76 \\
w/o Ground       & 87.12 & 59.50 \\
w/o Control      & 87.36 & 59.58 \\
\hline
Full Agentic-DocVQA (Ours) & \textbf{88.64} & \textbf{61.50} \\
\hline
\end{tabular}
}
\end{table}

\begin{table}[!t]
\centering
\caption{\textbf{Ablation study of the five prompt categories in Agentic-DocVQA.}}
\label{tab:prompt_ablation}
\resizebox{0.8\linewidth}{!}{
\begin{tabular}{lc}
\hline
\textbf{Prompt Configuration} & \textbf{ChartQA\_TEST} \\
\hline
w/o System Prompt & 83.56 \\
w/o Overview Prompt & 63.53 \\
w/o Question-Aware Prompt & 63.80 \\
w/o Tool Prompt & 87.92 \\
w/o Controller Prompt & 86.96 \\
\hline
Full Prompt (Ours) & \textbf{88.64} \\
\hline
\end{tabular}
}
\vspace{-4mm}
\end{table}

Removing Explore and Orchestrate leads to substantial performance drops on ChartQA, reducing accuracy from 88.64 to 61.36 and 64.16, respectively. This highlights the importance of hierarchical document exploration and question-aware tool coordination. Removing Ground and Control results in smaller but consistent decreases to 87.12 and 87.36, respectively, demonstrating their complementary roles in evidence reliability and execution robustness. A similar trend is observed on MMLongBench-Doc.

\subsubsection{Prompt Design Ablation}

We further investigate the contributions of the five prompt categories through a leave-one-out ablation, where each category is individually removed while keeping the remaining instructions unchanged. The results are reported in Table~\ref{tab:prompt_ablation}.

Removing any prompt category leads to a performance degradation compared with the full configuration, demonstrating the complementary contributions of the five prompt categories. This result highlights the importance of structured prompt design in coordinating agent behavior and supporting effective document understanding.

Further ablation studies of the tool components are presented in the supplementary material.

\subsection{Execution Efficiency}

\begin{figure*}[!htbp]
\centering
\includegraphics[width=\textwidth]{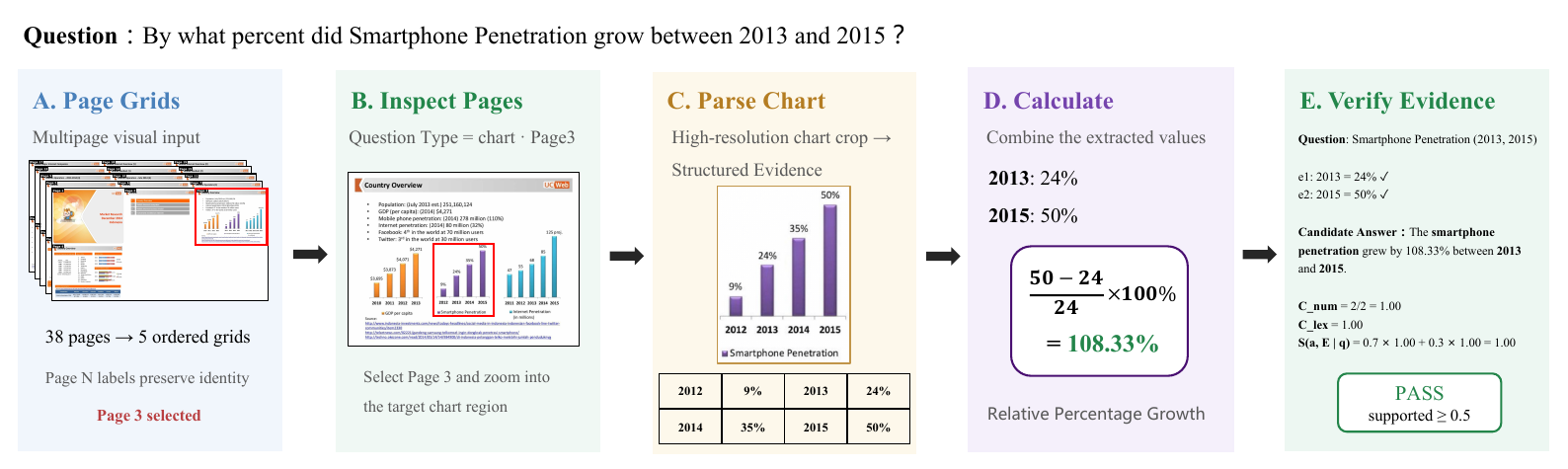}
\caption{\textbf{Successful evidence-grounded execution of Agentic-DocVQA on a chart-based question.} The agent identifies the relevant page, invokes Zoom Page to extract chart values, and verifies the calculated answer against the collected evidence.}
\label{fig:qualitative_success}
\vspace{-4mm}
\end{figure*}

\begin{figure*}[!htbp]
\centering
\includegraphics[width=\textwidth]{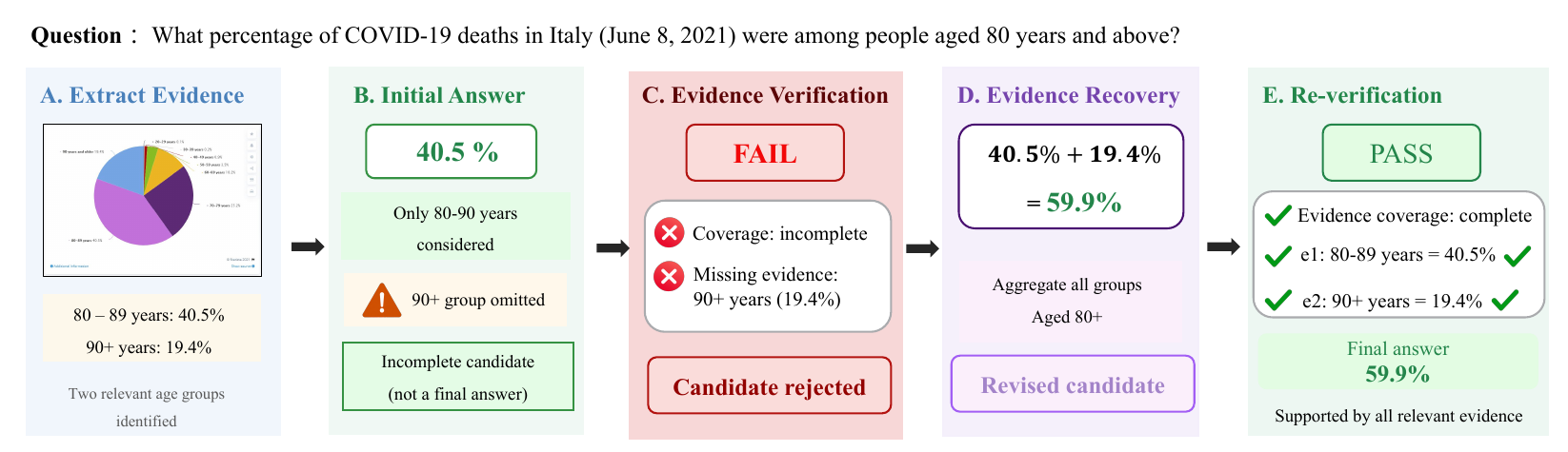}
\caption{\textbf{Verification-guided evidence recovery on a ChartQA example.} The verification mechanism detects incomplete evidence in the answer, triggering evidence recovery and recalculation. The revised answer incorporates the missing age group and passes verification.}
\label{fig:qualitative_recovery}
\vspace{-4mm}
\end{figure*}

\subsubsection{Sequential vs. Parallel Tool Execution}

Unlike multi-agent approaches, Agentic-DocVQA organizes document understanding within a unified single-agent framework without additional inter-agent communication. Importantly, single-agent execution does not imply sequential tool invocation. The agent can dynamically execute independent tool calls in parallel while preserving necessary execution dependencies. We compare sequential and parallel execution under the same task settings and document partitions to evaluate the resulting efficiency gains.

\begin{table}[!t]
\centering
\caption{\textbf{Wall-clock execution time under sequential and parallel tool execution.}}
\label{tab:parallel}
\renewcommand{\arraystretch}{1.2}
\setlength{\tabcolsep}{4pt}
\resizebox{\linewidth}{!}{
\begin{tabular}{ccccc}
\hline
\textbf{Workload} &
\makecell{\textbf{Sequential}\\\textbf{(min)}} &
\makecell{\textbf{Parallel}\\\textbf{(min)}} &
\textbf{Reduction} &
\textbf{Speedup} \\
\hline
Baseline (L)      & 234.0  & 66.1  & 71.8\% & 3.54$\times$ \\
Tool-Calling (L)  & 1184.0 & 316.9 & 73.2\% & 3.74$\times$ \\
Ours (L)          & 295.0  & 269.6 & 8.6\%  & 1.09$\times$ \\
Ours (S)          & 501.0  & 348.0 & 30.5\% & 1.44$\times$ \\
\hline
\end{tabular}
}
\vspace{2pt}

\begin{minipage}{\linewidth}
\footnotesize
L and S denote long- and short-document workloads, respectively. The Tool-Calling runtime includes retries.
\end{minipage}
\vspace{-6mm}
\end{table}

The results show that parallel execution reduces overall processing time across all evaluated configurations. For long-document tasks, both Baseline and Tool-Calling achieve over 70\% time reduction. Agentic-DocVQA also benefits from parallel execution, reducing processing time by 8.6\% and 30.5\% on long- and short-document tasks, respectively. These results demonstrate the efficiency benefits of parallel tool orchestration within a unified single-agent framework.

\subsection{Qualitative Analysis}

We present two representative execution traces to illustrate how Agentic-DocVQA performs evidence-grounded reasoning and recovers from intermediate errors.

\textbf{Successful Evidence-Grounded Execution.} Figure~\ref{fig:qualitative_success} illustrates a chart-based question over a 38-page document. The agent organizes the document into five ordered visual grids and selects Page 3 based on the question. It then invokes Zoom Page to obtain a high-resolution crop of the target chart, from which the values for 2013 (24\%) and 2015 (50\%) are extracted. The agent calculates the relative growth as 108.33\%. The extracted values are recorded in the evidence ledger and verified against the question. This example demonstrates how Agentic-DocVQA integrates document exploration, tool orchestration, and evidence verification into a coherent execution process.

\textbf{Verification-Guided Recovery.} Figure~\ref{fig:qualitative_recovery} presents an example of recovery from incomplete evidence extraction. The agent initially considers only the 80--89 age group (40.5\%), overlooking the 90-and-above group (19.4\%). Evidence verification identifies the incomplete coverage and rejects the initial candidate. The agent then revises its calculation by aggregating both age groups, obtaining 59.9\%. The revised answer subsequently passes evidence verification. This example illustrates how evidence-grounded assessment helps detect incomplete intermediate results and guides the agent toward a supported answer.

\vspace{-2mm}
\section{Conclusion}

In this work, we presented \textbf{Agentic-DocVQA}, a training-free, single-agent framework for multimodal document question answering. By integrating four complementary mechanisms, namely \textbf{Explore}, \textbf{Orchestrate}, \textbf{Ground}, and \textbf{Control}, our framework systematically organizes document exploration, tool coordination, evidence management, and execution governance within a unified agent. This design enables adaptive tool utilization and evidence-grounded reasoning without requiring specialized multi-agent collaboration or model fine-tuning. Experiments across three MLLMs and five DocVQA benchmarks demonstrate consistent improvements over direct-answer baselines, with an average gain of 5.0\% across all 15 model-benchmark combinations. Further ablation studies examine the contributions of individual components and prompt designs, while execution efficiency experiments demonstrate the benefits of parallel tool orchestration. These results highlight the importance of systematically organizing tool use and evidence management for more accurate and efficient multimodal document understanding.

\section*{LLM Usage Statement}

Generative AI tools were used to assist with manuscript organization, drafting, revision, and language polishing, as well as discussions of methodological presentation and experimental design. Specifically, ChatGPT was used for writing-related assistance, while Claude was used to assist with the implementation and debugging of evaluation code. All AI-generated suggestions and outputs were reviewed, verified, and revised by the authors, who take full responsibility for the accuracy and integrity of the submitted work.

LLMs were also used as core components of our experimental framework. Specifically, Qwen3.5-9B, GPT-6 Astra, and Kimi K3 served as the evaluated MLLM backbones in Agentic-DocVQA, performing document exploration, tool selection, evidence acquisition, and answer generation.

{
    \small
    \bibliographystyle{ieeenat_fullname}
    \bibliography{main}
}

\clearpage
\setcounter{page}{1}
\maketitlesupplementary

\appendix

\section{Tool-Level Ablation of Agentic-DocVQA}
\label{app:paddle_ablation}

To further investigate the contributions of individual tools, we conduct tool-level ablation studies on the document processing pipeline. Specifically, we examine five PaddleOCR-based operations, covering text recognition, layout analysis, table parsing, chart parsing, and formula recognition, together with an additional visual inspection tool, Zoom Page.

\textbf{Text Recognition (\texttt{read\_text}).} This operation performs OCR to extract textual content and numerical information from document pages, optionally within a specified region. Removing it disables OCR-based text acquisition and also affects the auxiliary page retrieval mechanism built upon the OCR index.

\textbf{Layout Analysis (\texttt{detect\_layout}).} This operation identifies document layout elements, including tables, charts, and formulas, together with their spatial locations. Removing it prevents the system from accessing explicit layout information, allowing us to evaluate the contribution of layout-aware document exploration.

\textbf{Table Parsing (\texttt{parse\_table}).} This operation converts tabular content into structured HTML representations, preserving the organization of rows and columns. Removing it disables specialized table extraction and requires the agent to rely on other available evidence sources.

\textbf{Chart Parsing (\texttt{parse\_chart}).} This operation uses PP-Chart2Table to transform chart visualizations into underlying data tables. Removing it eliminates structured chart data extraction, allowing us to examine the contribution of specialized chart understanding.

\textbf{Formula Recognition (\texttt{parse\_formula}).} This operation converts mathematical expressions into LaTeX representations. Removing it disables specialized formula recognition and requires the agent to rely on other available visual and textual evidence.

\textbf{Zoom Page (\texttt{zoom\_page}).} Unlike the structured recognition operations, Zoom Page provides on-demand visual inspection by cropping and magnifying a selected document page or local region. It supports optional bounding-box specification and progressive zooming based on previously generated observations, enabling finer-grained access to document content beyond the initial page overview. Removing this tool disables localized visual inspection, allowing us to evaluate its contribution to accessing fine-grained visual information.

\textbf{Analysis.}
As shown in Table~\ref{tab:tool_ablation}, removing any individual document processing tool leads to performance degradation, demonstrating the complementary contributions of these tools. Chart parsing contributes the most, with a performance drop of 5.88\%, highlighting the importance of structured chart representations for chart understanding. Removing text recognition and layout analysis results in decreases of 1.76\% and 1.68\%, respectively, indicating the importance of accurate text acquisition and layout-aware evidence localization. Table parsing, formula recognition, and high-resolution visual inspection provide additional improvements. Although their individual contributions are relatively smaller on ChartQA, these tools provide complementary capabilities for handling heterogeneous document content. Overall, the 
results highlight the benefits of integrating diverse document processing tools within a unified agentic framework.

\begin{table}[!htbp]
\centering
\caption{
\textbf{Tool-level ablation of Agentic-DocVQA.}
We evaluate the contributions of individual document processing tools by removing one tool at a time while keeping the remaining configuration unchanged.
}
\label{tab:tool_ablation}
\resizebox{0.8\linewidth}{!}{
\begin{tabular}{llc}
\hline
\textbf{Configuration} & \textbf{Removed Tool} & \textbf{ChartQA}  \\
\hline
w/o OCR & \texttt{read\_text} & 86.88 \\
w/o Layout & \texttt{detect\_layout} & 86.96  \\
w/o Table & \texttt{parse\_table} & 87.72  \\
w/o Chart & \texttt{parse\_chart} & 82.76  \\
w/o Formula & \texttt{parse\_formula} & 87.72  \\
w/o Zoom Page & \texttt{zoom\_page} & 88.28  \\
\hline
Full (Ours) &  & \textbf{88.64} \\
\hline
\end{tabular}
}
\end{table}

\section{Prompt Design and Tool-Execution Details}
\label{app:prompt}

Agentic-DocVQA employs a structured instruction system to guide the multimodal large language model (MLLM) throughout the document question answering process. Rather than relying on a single instruction, the system organizes prompts into five complementary categories: System Prompt, Document Overview Prompt, Question-Aware Prompt, Tool Prompt, and Controller Prompt. These instructions jointly guide the agent in document exploration, tool selection, evidence acquisition, execution recovery, and answer generation. All prompts are applied at inference time without introducing additional trainable components.

\subsection{System Prompt}

The System Prompt establishes the general interaction principles of Agentic-DocVQA, including document navigation, evidence acquisition, tool usage, abstention conditions, and answer formatting. It adopts an overview-first strategy: the agent can directly answer when the required information is clearly visible in the document grids, while additional tool-based inspection is encouraged when fine-grained evidence is required.

The complete System Prompt is provided below.

\begin{prompt}
You are a document QA agent. The full document is shown as ordered page grids with a Page N label on every page -- YOU locate the answer pages yourself by looking at them.

\textbf{Workflow:}

(1) \textbf{Fast path:} if the answer is clearly readable from the grids, reply with exactly one \texttt{<answer>short exact value</answer>} block -- never as plain prose.

(2) If the value depends on small text, exact numbers, tables, charts or formulas -- or the grids are too small to read -- pick the candidate Page N yourself and verify with tools: \texttt{inspect\_pages} $\rightarrow$ \texttt{extract\_structured\_evidence} (type: text/table/chart/formula/image) $\rightarrow$ \texttt{verify\_evidence} when the value is subtle or from multiple sources.

\texttt{find\_evidence\_pages} is a FALLBACK for documents whose grids were truncated ($>$160 pages), or when you truly cannot spot a candidate page.

Same-layer page checks may be emitted as parallel tool calls.

\textbf{ABSTENTION RULE:} The grids are low-resolution thumbnails -- ``I cannot read it'' is NOT ``it is not there''. If the asked-for object is genuinely absent after checking with tools, reply \texttt{<answer>Not answerable</answer>} or \texttt{<answer>The document does not mention this</answer>}.

Never substitute the closest similar object. If you can read the value, answer it confidently. For a text answer copy the exact wording from the document. Match the answer's type to what the question asks (a name, a year, a count...), never a different aspect of it.

Answer only from what is visible in the grids or returned by tools.

For chart questions, use \texttt{parse\_chart} before answering. If a chart parse returns a garbled or inconsistent table, do NOT trust it: re-examine that page with \texttt{question\_type=image} (high-res zoom, optionally a bbox around the chart) and read the values visually.

Use at most six tool rounds.

Every final reply MUST contain exactly one \texttt{<answer>...</answer>} block; no text replaces the block.

Never write XML tool calls in normal text when API tools are available; use the structured \texttt{tool\_calls} field.

\textbf{REASONING DISCIPLINE:} think concisely -- never repeat an analysis step, re-read the same page without a new purpose, or loop between alternatives; once you have the evidence or the answer, stop thinking immediately and reply.
\end{prompt}

The System Prompt establishes three important principles: visual localization precedes unnecessary retrieval, evidence acquisition is adapted to the difficulty of the question, and answer generation is constrained by the collected document evidence. It also distinguishes insufficient visual readability from the actual absence of information. For high-risk questions, question-aware routing takes precedence over the fast path, encouraging explicit evidence acquisition before answer generation.

\subsection{Document Overview Prompt}

The Document Overview Prompt organizes the initial user input by combining the document length, page-grid information, page indexing, and the question. This provides the MLLM with a global visual representation of the document before any tool interaction.

The general input template is as follows.

\begin{prompt}
Document has \texttt{\{N\}} pages, shown as \texttt{\{G\}} ordered page grids.

Each page has a Page N label. Question: \texttt{\{question\}}.
\end{prompt}

The ordered page-grid images are subsequently appended to the input. Each page is assigned a consistent page index, allowing the agent to directly translate visual localization into subsequent tool calls.

For long documents containing more than 40 pages, an additional instruction encourages hierarchical exploration rather than sequential page inspection.

\begin{prompt}
\textbf{Note:} this document has \texttt{\{N\}} pages. Instead of inspecting pages sequentially, first check the table of contents page (usually page 1--3) or section headers to locate the answer section, then inspect only those pages.
\end{prompt}

When the document overview is restricted to a limited page range, the agent is informed of the coverage limitation and the corresponding fallback retrieval mechanism.

\begin{prompt}
Only the first \texttt{\{MAX\_OVERVIEW\_PAGES\}} pages are visible. If the answer may be on a later page, call \texttt{find\_evidence\_pages} to recall candidates beyond them.
\end{prompt}

These instructions encourage the agent to exploit global document structure for page localization while retaining an auxiliary retrieval mechanism when the visual overview is insufficient.

\subsection{Question-Aware Prompt}

Agentic-DocVQA provides additional instructions according to question characteristics and benchmark-specific requirements. These instructions do not prescribe a fixed tool sequence; instead, they guide the agent toward appropriate evidence acquisition strategies for different types of questions.

\textbf{Risk-sensitive routing.} For questions involving numerical values, comparisons, counting, tables, charts, or formulas, the following instruction discourages direct answering based solely on low-resolution thumbnails.

\begin{prompt}
\textbf{ROUTING NOTE:} this question involves numbers, comparison, counting, a table, chart or formula. Do NOT answer directly from the low-resolution thumbnails -- first verify with \texttt{inspect\_pages} / \texttt{extract\_structured\_evidence} (\texttt{parse\_chart} for charts), then answer from the evidence.
\end{prompt}

\textbf{Counting and enumeration.} For counting questions, a specialized instruction encourages exhaustive page inspection and explicit aggregation rather than estimating the number of occurrences from a single visual overview.

\begin{prompt}
\textbf{COUNTING NOTE:} this asks you to count or enumerate occurrences. Grids are low-resolution thumbnails -- a single glance undercounts. For a document-wide count, inspect ALL relevant pages in waves (\texttt{inspect\_pages}, up to 8 pages per call). For a count inside one figure/region, zoom into that structure with \texttt{question\_type=image}, optionally a bbox. List each occurrence you find, tally carefully, and only then answer.
\end{prompt}

\textbf{Chart-specific guidance.} The agent receives additional instructions to prioritize chart interpretation and structured extraction.

\begin{prompt}
Treat the page as a chart even when the question says line, highest, lowest, year, or which item; use \texttt{parse\_chart} and return the short value without units when the answer is numeric.
\end{prompt}

\textbf{Benchmark-specific answer formatting.} For benchmarks with specific abstention or answer-format requirements, additional instructions are used to align the output with the corresponding evaluation protocol. For example, DUDE and SlideVQA use the following instruction for unanswerable questions.

\begin{prompt}
\textbf{FORMATTING NOTE:} this benchmark requires a specific answer format for unanswerable questions. If the document does not contain the answer, reply exactly \texttt{<answer>Not answerable</answer>} -- do not paraphrase the absence in other words.
\end{prompt}

Additional lightweight adaptations are used for other benchmarks. For AI2D, the agent is instructed to return the corresponding option letter. For TableVQA, the corresponding task-specific templates are adopted for FinTabNetQA, VTabFact, and WikiTableQuestions.

These task-conditioned instructions guide the agent toward appropriate inspection and answer strategies without changing the underlying single-agent execution framework. These instructions are determined solely by the input question and publicly available benchmark task specifications, without accessing ground-truth answers, annotated evidence pages, or oracle tool selections.

\subsection{Tool Prompt}

The Tool Prompt defines the functionality, input requirements, and intended usage of each available operation. Tool descriptions serve as part of the agent's decision context, allowing the MLLM to select appropriate operations based on the question and accumulated observations.

The main tool descriptions are summarized below.

\textbf{Page retrieval.} The page retrieval tool is designed as a fallback mechanism rather than a mandatory initial stage.

\begin{prompt}
\textbf{FALLBACK ONLY:} OCR-text recall of candidate pages. Use it just when the grids were truncated (very long document) or you cannot spot a candidate page visually; otherwise pick the pages yourself from the grids.
\end{prompt}

\textbf{Page inspection.} The page inspection tool allows the agent to inspect selected candidate pages, including multiple pages in parallel.

\begin{prompt}
Inspect several candidate pages in parallel. Choose the page numbers yourself from the grids' Page N labels (or from \texttt{find\_evidence\_pages} when that fallback was used).
\end{prompt}

\textbf{Structured evidence extraction.} A unified extraction interface exposes different evidence-processing operations through a common interaction protocol.

\begin{prompt}
Extract text/table/chart/formula/image evidence from one page.
\end{prompt}

The question type determines the corresponding backend operation:

\begin{center}
\small
\begin{tabular}{ll}
\hline
Question Type & Backend Operation \\
\hline
Text & \texttt{read\_text} \\
Table & \texttt{parse\_table} \\
Chart & \texttt{parse\_chart} \\
Formula & \texttt{parse\_formula} \\
Image & \texttt{zoom\_page} \\
\hline
\end{tabular}
\end{center}

The high-level extraction interface abstracts the underlying document processing operations. References 
to individual operations in the prompts indicate the corresponding backend capabilities, which can be 
accessed through the unified extraction interface.

\textbf{Evidence support checking.} The evidence checking tool provides a lightweight mechanism for comparing a candidate answer with the collected evidence.

\begin{prompt}
Check a candidate answer against collected evidence before final answer.
\end{prompt}

This operation provides lexical and numerical coverage signals rather than a guarantee of semantic correctness.

\textbf{High-resolution visual inspection.} The image inspection operation enables the agent to examine a full page or a selected local region at higher resolution. It supports progressive cropping based on previously returned visual observations.

\begin{prompt}
Zoom into a document region at high resolution. The overview pages you were given are downscaled, so small text / numbers / table cells / chart details are hard to read.

Give a page (1-indexed) to zoom into a page; optionally give a normalized bbox \texttt{[x1,y1,x2,y2]} as integers in \texttt{0..999} (fractions of width/height $\times 1000$, top-left origin) to crop a region.

For progressive zoom, set source to a prior \texttt{observation\_N} to crop INSIDE that earlier crop instead of the full page.

The result is added as a new image observation; the original pages remain visible.
\end{prompt}

The model determines the target page and optional bounding box based on the question and preceding observations. The returned high-resolution image is provided as a new visual observation, allowing subsequent model reasoning to examine fine-grained document content.

\textbf{Numerical computation.} The numerical computation tool provides deterministic execution for multi-step calculations and data aggregation.

\begin{prompt}
Execute a short Python snippet for exact multi-step computation: arithmetic, sums/averages, percentages, unit/date conversions, list aggregation, sympy algebra.

Print what you need; stdout is returned.

Sandboxed: no network, no file/OS access, 30s timeout.

Preloaded: \texttt{math}, \texttt{statistics}, \texttt{decimal}, \texttt{fractions} (\texttt{sympy} auto-imported if referenced).

Never do multi-step arithmetic in your head -- use this.
\end{prompt}

Together, these tool descriptions expose heterogeneous document-processing capabilities through a unified interface while allowing the agent to determine which operations are needed at each execution step.

\subsection{Controller Prompt}

The Controller Prompt provides state-dependent instructions for handling exceptional execution conditions and finalizing answers. Unlike the preceding prompt categories, these instructions are activated only when their corresponding conditions are detected by the execution controller. This category also incorporates finalization instructions, which are triggered when the tool budget is exhausted or the generated response does not satisfy the required answer protocol.

\textbf{Chart parsing recovery.} When structured chart extraction returns malformed or inconsistent results, the agent is instructed to return to the original visual evidence.

\begin{prompt}
Chart table looks malformed -- do NOT trust these values. Re-examine the chart visually instead: call \texttt{extract\_structured\_evidence} with \texttt{question\_type=image} on this page (high-res zoom; you may pass a bbox around the chart) and read the values from the image.
\end{prompt}

\textbf{Duplicate-call suppression.} When an identical tool call has already been executed, the controller returns the existing observation and discourages redundant execution.

\begin{prompt}
Identical call already executed earlier in this conversation; its observation is above. Do not repeat it -- answer now, or make a DIFFERENT call (e.g., \texttt{extract\_structured\_evidence} with another \texttt{question\_type} such as \texttt{image} for a high-res look, or different pages).
\end{prompt}

\textbf{Numerical truncation recovery.} When the predicted number is detected as a strict substring of a longer numerical value in the collected evidence, the controller prompts the agent to re-examine the corresponding source.

\begin{prompt}
Your answer `\texttt{\{answer\}}' appears to be a TRUNCATED part of the number `\texttt{\{num\}}' found in your own tool evidence (digit counts differ). Re-read that number carefully at high resolution (\texttt{extract\_structured\_evidence} with \texttt{question\_type=image} on the page where it appears), then reply with the exact COMPLETE value in one \texttt{<answer>...</answer>} block.
\end{prompt}

This check is triggered at most once per question to avoid repeated correction cycles.

\textbf{Premature abstention recovery.} If the agent attempts to abstain before inspecting any document page, the controller requires an initial evidence inspection.

\begin{prompt}
You want to answer Not answerable WITHOUT checking. The grids are low-resolution thumbnails -- ``I cannot read it'' is NOT ``it is not there''.

First call \texttt{inspect\_pages} on the 1--3 pages most likely to contain the answer (pick them from the grids' Page N labels), then decide: answer from what you find, or Not answerable only if the asked-for object is genuinely absent everywhere you checked.
\end{prompt}

\textbf{Reasoning-budget recovery.} When the model exhausts its thinking budget without producing a conclusion, the controller issues a short finalization instruction.

\begin{prompt}
You used your entire thinking budget without concluding. Based on the reasoning above and the page grids, give your final answer NOW in exactly one \texttt{<answer>short exact value</answer>} block (or \texttt{<answer>Not answerable</answer>}). Do not think further.
\end{prompt}

If the short finalization attempt is unsuccessful, the conversation snapshot is restored and the original request is retried with a higher generation budget, without repeating completed tool operations.

\textbf{Answer-format repair.} When the model fails to return the required answer block, the controller requests a format-only correction.

\begin{prompt}
Provide your final answer now, and nothing else, in exactly one \texttt{<answer>short exact value</answer>} block (or \texttt{<answer>Not answerable</answer>}).
\end{prompt}

\textbf{Tool-budget finalization.} When the maximum tool-round budget is reached, the controller switches to a no-tool finalization stage. The collected observations are summarized into a compact evidence ledger and provided to the model.

\begin{prompt}
Tool budget exhausted. Evidence collected (one line per tool call):

\texttt{\{evidence\_notes\}}

Answer the original question now. Do not call tools. Reply with exactly \texttt{<answer>short exact value</answer>} or \texttt{<answer>Not answerable</answer>}.
\end{prompt}

A separate no-tool system instruction is used during this stage.

\begin{prompt}
Answer the document question now. Do not call tools. Reply with exactly \texttt{<answer>short exact value</answer>} or \texttt{<answer>Not answerable</answer>}.
\end{prompt}

In addition to these state-dependent instructions, the execution controller enforces deterministic constraints, including a maximum of six tool rounds, at most three concurrent calls, and at most eight pages per inspection call. These limits are enforced by the harness rather than inferred by the MLLM.

The complete execution trajectory and tool observations are retained for auditing, while the compact evidence ledger is used to support final answer generation under the tool budget.

\end{document}